\documentclass[letterpaper]{article} 
\usepackage[preprint]{aaai2027}                
\usepackage[hyphens]{url}            
\usepackage{graphicx}                
\usepackage{natbib}                  
\usepackage{caption}                 
\usepackage{booktabs}
\usepackage{colortbl}
\usepackage{tabularx}  %
\usepackage{amsmath}
\usepackage{amssymb}
\usepackage{algorithm}
\usepackage{algorithmic}
\definecolor{oursrow}{HTML}{FDF1EE}
\definecolor{headgray}{gray}{0.90}
\definecolor{gainnavy}{HTML}{A8432C}
\newcommand{\gain}[1]{{\color{gainnavy}(#1)}}
\newcommand{\second}[1]{\underline{#1}}

\newcommand{\VG}{\mathit{VG}}

\title{When Solver Progress Outruns Selection in Self-Evolving Agents}

\author{
  ZhenDong Zhang\equalcontrib\textsuperscript{\rm 1,\rm 5},
  Ziqian Wang\equalcontrib\textsuperscript{\rm 2},
  Zhaorong Wang\textsuperscript{\rm 3},
  Yu Jing\textsuperscript{\rm 4},
  Zhen Shen\textsuperscript{\rm 5}\corresponding,
  Gang Xiong\textsuperscript{\rm 5}
}
\affiliations{
  \textsuperscript{\rm 1}Phancy Group\\
  \textsuperscript{\rm 2}Beijing Institute of Technology, Zhuhai\\
  \textsuperscript{\rm 3}Zhejiang University\\
  \textsuperscript{\rm 4}Tianjin University\\
  \textsuperscript{\rm 5}State Key Laboratory of Multimodal Artificial Intelligence Systems,\\
  Institute of Automation, Chinese Academy of Sciences\\
  zhangzhendong22@mails.ucas.ac.cn,
  ziqianwang@bit.edu.cn,
  ronwzr@zuaa.zju.edu.cn,
  jingyuvectory@gmail.com,
  \{zhen.shen, gang.xiong\}@ia.ac.cn
}

\begin{document}

\maketitle

\begin{abstract}
Self-evolving agents improve by rewriting the skills, prompts, memories, and
workflows of the \emph{solver} that generates candidate trajectories. On
multi-candidate tasks with auditable environment feedback, we identify a
\emph{Verification Plateau}, in which oracle coverage keeps rising during
solver evolution while realized accuracy lags behind. On AppWorld, the gap
between them widens from 8.7 to 23.8 points over ten rounds. Replaying identical
saved candidate pools through different verifiers traces this loss to correct
trajectories that a fixed verifier passes over and measures how much of it is
recoverable. We propose
\textbf{Retrospective Verifier Distillation (RVD)}, which turns post-commit
execution, test, state, and tool evidence into within-pool ranking supervision
for a lightweight verifier. The solver stays frozen, ambiguous evidence is left
unlabeled, and every verifier update must pass a one-use gate slice. On
identical pools, RVD improves realized accuracy over a pairwise prompted
selector by a significant 4.7 points on AppWorld and 4.1 points on
LiveCodeBench. Its gain over a fixed self-verifier grows after the solver evolves, and pairing RVD with
solver evolution gives the highest realized accuracy on all three benchmarks,
including SWE-bench Verified. Recovery increases with both the initial headroom
and the fraction of evidence available for labeling candidates.
\end{abstract}

\section{Introduction}
\label{sec:intro}
\begin{figure}[!t]
  \centering
  \includegraphics[width=\columnwidth]{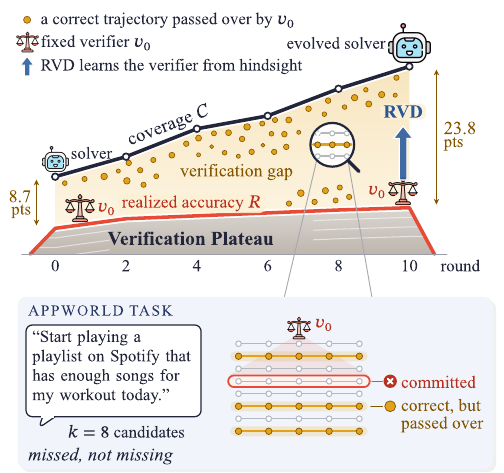}
  \caption{The Verification Plateau on the AppWorld pilot. Coverage climbs as
    the solver evolves, while realized accuracy under a fixed verifier lags
    behind. Dots are schematic.}
  \label{fig:teaser}
\end{figure}

Consider an AppWorld request to start a Spotify playlist that has enough songs
for today's workout. A tool-using agent~\cite{oodatool2026} samples several
candidate trajectories and must commit to one before any outcome is visible, so
success takes two steps: generating a correct trajectory and recognizing it.
Self-evolving systems revise memories, prompts, or agent programs, or train a
planning
policy~\cite{reflexion2023,adas2025,gepa2026,agentflow2026,memoria2026,stabilizingselfevo2026}, and these
revisions mainly strengthen generation. A correct trajectory can already be in
the pool and still be discarded by the selector, so solver progress need not
become task success.

Standard evaluations report one end-to-end success rate per checkpoint, which
mixes two quantities. Coverage $C$ is the probability that at least one of $k$
candidates is correct, and realized accuracy $R$ is the probability that the
selected candidate is correct. Weaver measures the gap between
them~\cite{weaver2025}, and learned verifiers such as V-STaR and LEVER narrow
it~\cite{vstar2024,lever2023}. We track this gap across solver rounds and
replay each saved pool with alternative verifiers. We call an evolution interval in which $C$ rises
while $R$ lags behind a \emph{Verification Plateau}. Figure~\ref{fig:teaser}
shows it on the AppWorld pilot, where the gap $C-R$ counts tasks whose pool
holds a correct trajectory that the selector passed over.

\begin{figure*}[t]
  \centering
  \includegraphics[width=\textwidth]{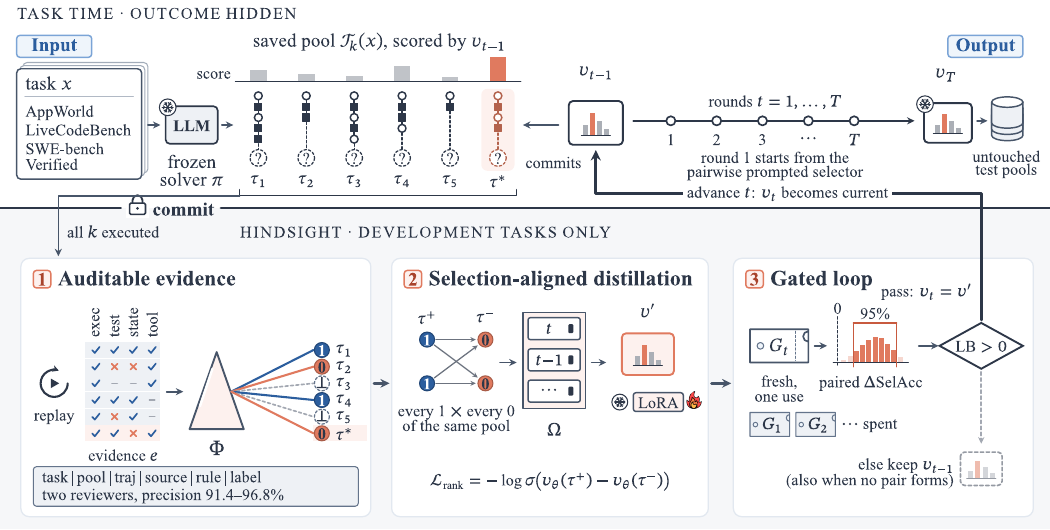}
  \caption{The RVD development loop. Above the commit line, the current verifier
    $v_{t-1}$ commits to one candidate before outcomes are visible. Below it,
    (1) the evidence policy $\Phi$ labels each candidate,
    (2) within-pool pairs train a candidate verifier $v'$, and (3) $v'$ replaces
    $v_{t-1}$ only if it passes the one-use gate slice $G_t$.}
  \label{fig:arch}
\end{figure*}

A ten-round pilot that evolves a Qwen3-8B solver with GEPA finds this plateau on
both AppWorld and LiveCodeBench, and the widening of the gap passes a
prespecified paired bootstrap test. Frozen-pool replay then holds the ordered
candidates, their labels, and $C$ fixed and swaps only the verifier, so any
recovery of $R$ is attributable to selection, and stronger selectors on the
same saved pools retrieve part of the lost accuracy. The loss is therefore \emph{missed rather than
missing}, and the selector is the component to improve.

We introduce \textbf{Retrospective Verifier Distillation (RVD)} to recover this
missed accuracy. At task time, the current verifier commits to one candidate
before any outcome is visible. After execution, an evidence policy turns
auditable execution, test, state, and tool records into a label for each
candidate and abstains when the evidence is ambiguous. Labeled candidates from
the same pool form preference pairs that train a lightweight verifier for later
tasks, while the solver stays frozen. A one-use gate slice accepts a new
verifier only when its improvement is statistically supported, and the final
verifier is frozen before untouched test evaluation.
Figure~\ref{fig:arch} summarizes this development loop.

On identical candidate pools, RVD improves realized accuracy over a pairwise
prompted selector by 4.7 points on AppWorld and 4.1 points on LiveCodeBench,
both significant, without changing coverage, and comes within 0.6 to 1.2 points
of a closed GPT-5.5 judge using a 38M-parameter adapter.
Ablations trace the gain to
auditable evidence and within-pool ranking, and it persists
at matched training-pair counts and without checker-derived labels. It grows
after the solver evolves, and pairing RVD with solver evolution gives the
highest realized accuracy on all three benchmarks. A boundary analysis shows
that the gain requires both selection headroom and evidence determinability, the fraction of evidence
available to the labeler. Routing by this boundary picked the better route in
8 of 9 prospective settings.

In summary, our contributions are as follows.
\begin{itemize}
  \item \textbf{A frozen-pool diagnostic} that tracks $C$, $R$, and their gap
    over solver-evolution rounds and replays immutable candidate pools to
    separate what the solver fails to generate from what the selector fails to
    choose.
  \item \textbf{Retrospective Verifier Distillation}, which converts auditable
    post-commit evidence into selection-aligned supervision with explicit
    abstention and gated updates, without changing the solver.
  \item \textbf{A controlled evaluation} on AppWorld, LiveCodeBench, and
    SWE-bench Verified that combines frozen-pool comparisons, component
    ablations, a solver-by-verifier interaction test, and a boundary analysis
    over headroom and evidence determinability that yields a routing rule.
\end{itemize}

\section{Related Work}
\label{sec:related}
\begin{figure*}[t]
  \centering
  \includegraphics[width=\textwidth]{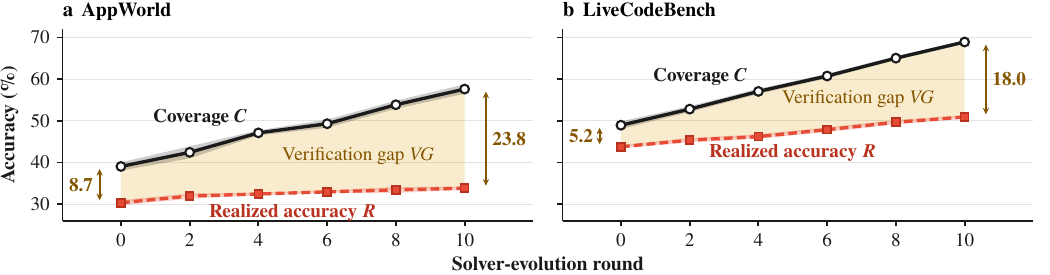}
  \caption{Solver evolution on pilot development tasks raises coverage faster
    than realized accuracy. Shading marks the verification gap, and bands show
    one standard deviation over five seeds.}
  \label{fig:pilot}
\end{figure*}

\paragraph{Solver and harness evolution.}
LLM agents interleave reasoning, actions, and tool
calls~\cite{react2023,toolformer2023,oodatool2026}, extend to multimodal deep
research~\cite{visiondeepresearch2026,videodeepresearch2026}, and compress the
long contexts they act on~\cite{taskawarekv2026,centralkv2026}. Self-improving
agents revise this loop. Self-Refine, Reflexion, and Voyager learn
from self-feedback, reflections, and skill
libraries~\cite{selfrefine2023,reflexion2023,voyager2023}. ADAS searches agent
designs~\cite{adas2025}, GEPA and Memoria evolve or repair
prompts~\cite{gepa2026,memoria2026}, AgentFlow optimizes planning within tool
use~\cite{agentflow2026}, and AgentEvolver reuses generated tasks and
experience~\cite{agentevolver2025}. Self-distillation and unsupervised
self-evolution further train models on their own
rollouts~\cite{dartsd2026,searchawaresd2026,stabilizingselfevo2026}. All of
these methods change how candidates are generated. Our diagnostic asks how much of the
resulting coverage the selector actually realizes.

\paragraph{Generation--verification gaps.}
Self-consistency, tree search, and best-of-$n$ sampling expose multiple
reasoning paths and rely on selection at test
time~\cite{selfconsistency2022,treeofthoughts2023,bestofliterature2024}, and
intrinsic self-correction without external feedback can degrade
accuracy~\cite{genvergap2023}, because an answer can use only the information
retained when it is produced~\cite{costofcompression2026}. Mind the Gap ties
self-improvement to the
generation--verification gap~\cite{mindthegap2024},
and Weaver measures Pass@$K$ minus verifier success and combines weak verifiers
to reduce it~\cite{weaver2025}. V-STaR trains verifiers from correct and
incorrect solutions and evaluates successive generator and verifier
checkpoints~\cite{vstar2024}, and generative verifiers cast reward modeling as
next-token prediction~\cite{genrm2025}. We track coverage and realized accuracy
across solver rounds and attribute the recovery on immutable pools.

\paragraph{Agent evaluators and execution-based verification.}
Math-Shepherd and automated process supervision build step-level signals for
reasoning~\cite{mathshepherd2024,omegaprm2024}. Agent-as-a-Judge evaluates
intermediate agent behavior~\cite{agentjudge2025}, and WebArbiter learns a
principle-guided process reward model for web
trajectories~\cite{webarbiter2026}. Self-Taught Evaluators train judges without
human preference labels~\cite{selftaughtevaluators2024}, data valuation
prioritizes the samples most worth training on~\cite{coalitions2026}, and
self-rewarding models use their own judgments to improve the
policy~\cite{rlsr2024,ceczero2026}. LEVER
reranks programs by reading their execution results at selection
time~\cite{lever2023}, and SWE-Gym trains trajectory verifiers from
task-outcome labels~\cite{swegym2025}. RVD instead scores only the pre-commit
transcript, labels the committed claim from post-commit evidence, and abstains
on ambiguous evidence, since supervision is only as reliable as what can be
observed~\cite{nofreealignment2026}.

\paragraph{Concurrent evaluator evolution.}
Concurrent work treats evaluation as part of self-evolution, showing how
false-pass bias disables skill retirement, co-evolving metrics, and gating
harness search~\cite{blindcurator2026,whogradesthegrader2026,gatedharness2026}, and
Pairwise Validator uses frozen pairwise judgments to guide parent--child agent
evolution~\cite{pairwisevalidator2026}. These methods change reward metrics,
harnesses, or judgment protocols. We hold candidate pools fixed and measure how
much accuracy auditable retrospective evidence recovers and where it stops.

\section{Solver Progress Can Outrun Selection}
\label{sec:pilot}
The plateau is a property of an evolving solver, so we measure it round by
round. We evolve a Qwen3-8B solver with GEPA for ten
rounds on development tasks from AppWorld and LiveCodeBench. At rounds
$r\in\{0,2,4,6,8,10\}$, the solver samples $k=8$ candidates per task with fixed
decoding parameters, and we save every ordered pool and score it with one
fixed self-verifier. Five seeds vary generation and evolution, while task
IDs, candidate count, verifier prompt, and environment version remain fixed.

For each pool, the official checker labels every candidate as correct or
incorrect, and the fixed verifier selects one candidate. Coverage $C_r$ and
realized accuracy $R_r$ are the empirical $C$ and $R$ at round $r$, and their
difference, the verification gap $\VG_r=C_r-R_r$, is the selection headroom that
the verifier leaves unrealized, following the generation--verification gap of
Weaver~\cite{weaver2025}. A plateau requires this gap to widen. With rounds 0
to 10 fixed in advance, we require the paired 95\% bootstrap interval for
$D=(C_{10}-C_0)-(R_{10}-R_0)$ to lie above zero.

Figure~\ref{fig:pilot} shows the Verification Plateau on both benchmarks. On
AppWorld, coverage rises from 39.0 to 57.6 while realized accuracy moves from
30.3 to 33.8, so the gap grows from 8.7 to 23.8 points. On LiveCodeBench,
coverage rises from 48.9 to 68.9 and realized accuracy from 43.8 to 50.9,
widening the gap from 5.2 to 18.0 points. The criterion holds with
$D=15.1$ $[12.4, 17.8]$ on AppWorld and $12.8$ $[10.3, 15.3]$ on LiveCodeBench,
and the plateau persists when the fixed verifier is the stronger GPT-5.5
judge, with $D=11.4$ $[8.9, 13.8]$ and $9.6$ $[7.2, 11.9]$.

Oracle selection recovers exactly $C_r$ from every saved pool, which rules out
checker and aggregation errors, so the loss lies in selection, and the
frozen-pool experiments test how much of it can be learned.

\subsection{Problem Formulation}
\label{sec:formulation}
Let $x$ be a task and $\pi$ a solver that samples an ordered
candidate pool $\mathcal{T}_k(x)=(\tau_1,\ldots,\tau_k)\sim\pi(\cdot\mid x)$.
An official checker supplies $y(\tau)\in\{0,1\}$ when a complete oracle is
available. A verifier $v$ scores each candidate and selects
$\tau^*=\tau_{i^*}$ with $i^*=\arg\max_{i}v(\tau_i)$, breaking ties by the
lowest index. We define
\begin{align}
C(\pi,k)&=\mathbb{E}_{x,\,\mathcal{T}_k(x)}\!\left[\max_{1\le i\le k}y(\tau_i)\right],\\
R(\pi,v,k)&=\mathbb{E}_{x,\,\mathcal{T}_k(x)}\!\left[y(\tau^*)\right],\\
\VG(\pi,v,k)&=C(\pi,k)-R(\pi,v,k)\geq 0.
\end{align}
Coverage depends on the solver, decoding, $k$, task set, and checker, and
realized accuracy also depends on the verifier, so we always report $C$, $R$,
and $\VG$ together. On a finite development slice, selection accuracy
($\mathrm{SelAcc}$) is the empirical analogue of $R$. It guides verifier
updates, while $R$ on untouched test pools remains the headline metric.

Frozen-pool replay fixes $\pi$, $k$, and every saved $\mathcal{T}_k(x)$ and
changes only $v$. Coverage then cannot change, so maximizing $R$ is equivalent
to reducing $\VG$. The route comparison lacks this property, because solver
adaptation changes the pools.

Recovering $\VG$ from retrospective evidence rests on four conditions. Headroom
requires missed correct candidates in the pools, determinability requires
enough labeled candidates, precision requires accurate labels, and transfer
requires their ranking signal to carry over to untouched tasks. RVD is built
around these conditions, and the experiments test transfer on test pools,
precision and label volume in the ablations, and headroom and determinability
in the boundary analysis.

\section{Retrospective Verifier Distillation (RVD)}
\label{sec:method}
RVD learns a verifier from the outcomes of completed development tasks and uses
it on later tasks. Figure~\ref{fig:arch} splits each round at the moment of
commitment. Above the commit line, the current verifier selects a candidate
while every outcome is still hidden. Below it, evidence from completed tasks
trains the next verifier, which crosses back only through the gate.

\subsection{Auditable Retrospective Evidence}

\begin{table}[t]
  \centering
  \small
  \setlength{\tabcolsep}{4pt}%
  \begin{tabularx}{\columnwidth}{>{\raggedright\arraybackslash}p{0.245\columnwidth}>{\raggedright\arraybackslash}X}
    \specialrule{\heavyrulewidth}{0pt}{0pt}
    \rowcolor{headgray}
    \rule{0pt}{3.0ex}Benchmark & Admissible evidence and abstention boundary \\[0.9ex]
    \specialrule{\lightrulewidth}{0pt}{\belowrulesep}
    AppWorld & API validity, execution errors, audited state transitions, and
      final-goal checks; abstain when success cannot be localized. \\
    \addlinespace[0.5ex]
    LiveCodeBench & Compile and runtime outcomes and frozen development tests;
      abstain when a test does not exercise the judged claim. \\
    \addlinespace[0.5ex]
    SWE-bench Verified & Patch and build outcomes and task-specific development
      tests; abstain when failures remain semantically unlocalized. \\
    \bottomrule
  \end{tabularx}
  \caption{Evidence contract. RVD labels only prespecified, auditable events
    and abstains on ambiguous evidence.}
  \label{tab:evidence_contract}
\end{table}

A terminal failure does not reveal which claim made an incorrect candidate look
preferable, so RVD labels candidates through a benchmark-specific evidence
policy $\Phi$. On development tasks, all $k$ candidates are executed after
commitment, and their execution, test, state, and tool records $e$ are logged.
$\Phi$ judges the claim that a candidate commits to, such as the player state that
the Spotify request should produce, instead of overall task success. It emits $\Phi(\tau,e)=1$
only if a state or test check covers that claim and every check on it passes,
emits 0 only if a failure on the claim is never recovered, and abstains with
$\bot$ otherwise. A failed write that is retried until the audited end state
matches therefore receives 1, while partial success, where only checks that
miss the claim pass, and conflicting evidence both receive $\bot$. Because
labels attach to claims rather than to task outcomes, a pool whose candidates
all pass or all fail the official checker can still yield pairs, and such pools
supply 28\% of the paired development tasks.
Table~\ref{tab:evidence_contract} lists the admissible evidence and the
abstention boundary for each benchmark.

Two reviewers audit the emitted labels on development data. Precision is the
share of emitted labels that both reviewers find supported by the trace, and
yield is the share of eligible candidates that receive a label other than
$\bot$. Audited precision is 95.5, 96.8, and 91.4\% on AppWorld, LiveCodeBench,
and SWE-bench Verified. On AppWorld, final-goal checks, API validity, execution
errors, and state transitions supply 28, 31, 24, and 17\% of the labels, with
precision 98.2, 96.5, 94.8, and 90.1\%. Each record stores its task, pool, and trajectory
identifiers, evidence source, rule, and label, and $\Phi$ is frozen before
final evaluation.

\subsection{Selection-Aligned Distillation}

Deployment selects one candidate from a pool, so RVD trains the verifier to rank
candidates within a pool. Any candidate labeled 1 and any candidate labeled 0
from the same task's pool form a preference pair $(\tau^+,\tau^-)$, and a
verifier adapter $v_\theta$ minimizes
\begin{equation}
  \mathcal{L}_{\mathrm{rank}}=
  -\log\sigma\!\left(v_\theta(\tau^+)-v_\theta(\tau^-)\right),
  \label{eq:rankloss}
\end{equation}
where $\sigma$ is the logistic sigmoid. Exact duplicate trajectories never form
repeated pairs. The verifier reads only the task and the pre-commit candidate
transcript, so it never sees the outcome of the task it selects for.

Post-commit evidence can still train this verifier because it supplies only
labels, not inputs. It marks which visible behaviors, such as an unhandled tool error or
a skipped state read, preceded a broken claim, and the ranking loss teaches the
verifier to rank such transcripts lower on unseen tasks. Claim-level labels also
give credit inside uniform pools, where a candidate whose audited writes succeed
ranks above one whose writes fail even when both miss the task.

\begin{table*}[t]
\centering
\small
\begin{tabularx}{\textwidth}{l*{4}{>{\centering\arraybackslash}X}}
\specialrule{\heavyrulewidth}{0pt}{0pt}
\rowcolor{headgray}
\rule{0pt}{3.0ex}Selector & AppWorld $R\uparrow$ & LiveCodeBench $R\uparrow$ & SWE-bench V. $R\uparrow$ & Average $\uparrow$ \\[0.9ex]
\specialrule{\lightrulewidth}{0pt}{\belowrulesep}
\multicolumn{5}{l}{\textbf{\textit{Practical open-weight selectors}}} \\
Static self-verifier & 34.3 $\pm$ 1.0 & 52.6 $\pm$ 2.0 & 28.7 $\pm$ 1.0 & 38.6 \\
Weaver & 38.9 $\pm$ 1.4 & 57.7 $\pm$ 1.0 & 32.1 $\pm$ 1.0 & 42.9 \\
V-STaR & 39.2 $\pm$ 1.1 & 58.4 $\pm$ 2.1 & 31.8 $\pm$ 1.2 & 43.1 \\
Pairwise prompted selector & \second{40.1} $\pm$ 1.3 & \second{58.9} $\pm$ 0.8 & \second{33.6} $\pm$ 2.8 & \second{44.2} \\
\rowcolor{oursrow}
\textbf{RVD (ours)} & \textbf{44.8} $\pm$ 1.8 \gain{+4.7$^{\dagger}$} & \textbf{63.0} $\pm$ 1.2 \gain{+4.1$^{\dagger}$} & \textbf{34.4} $\pm$ 2.7 \gain{+0.8} & \textbf{47.4} \gain{+3.2} \\
\midrule
\multicolumn{5}{l}{\textbf{\textit{Closed judge and upper bound}}} \\
GPT-5.5 judge & 45.4 $\pm$ 1.6 & 63.9 $\pm$ 1.2 & 35.6 $\pm$ 1.8 & 48.3 \\
Oracle coverage & 57.1 $\pm$ 1.7 & 70.1 $\pm$ 1.3 & 45.4 $\pm$ 1.9 & 57.5 \\
\bottomrule
\end{tabularx}
\caption{Realized accuracy (\%) on identical frozen pools. Bold and underline mark the best and second-best practical selectors, parentheses give RVD's gain over the pairwise prompted selector, and $\dagger$ marks Holm-adjusted significance.}
\label{tab:frozen_pool}
\end{table*}
\begin{table*}[t]
\centering
\small
\begin{tabularx}{\textwidth}{l*{4}{>{\centering\arraybackslash}X}}
\specialrule{\heavyrulewidth}{0pt}{0pt}
\rowcolor{headgray}
\rule{0pt}{3.0ex}Adaptation route & AppWorld $C/R\uparrow$ & LiveCodeBench $C/R\uparrow$ & SWE-bench V. $C/R\uparrow$ & GPU-h $\downarrow$ \\[0.9ex]
\specialrule{\lightrulewidth}{0pt}{\belowrulesep}
No adaptation & 44.6/32.1 & 55.0/47.1 & 36.9/26.8 & 26.7 \\
\midrule
GEPA & 56.3/39.0 & 65.3/54.9 & 44.2/31.6 & 59.9 \\
AgentFlow & \textbf{59.2}/42.0 & \textbf{69.2}/57.8 & \textbf{47.5}/33.6 & 88.1 \\
\midrule
\rowcolor{oursrow}
RVD (ours) & 44.6/41.9 & 55.0/53.5 & 36.9/30.2 & 34.3 \\
\rowcolor{oursrow}
GEPA + RVD & 56.3/\textbf{47.6} & 65.3/\textbf{61.4} & 44.2/\textbf{35.0} & 67.7 \\
\bottomrule
\end{tabularx}
\caption{Adaptation routes, each with its own candidate pools and GPU-hours, so the table compares what each route changes and is not a matched-budget comparison. Cells give coverage/realized accuracy (\%), and bold marks the best of each.}
\label{tab:matched_compute}
\end{table*}

\subsection{Gated Development Loop}

An update fitted to one development slice need not select better on new tasks,
so RVD tests every update before accepting it. RVD runs for $T$ rounds while the
solver stays frozen. Each round collects
evidence on the current development slice, adds the new pairs to an evidence
buffer $\Omega$, trains a candidate checkpoint $v'$ on $\Omega$, and evaluates
$v'$ once on a fresh gate slice $G_t$ of 40 labeled development tasks. The
checkpoint replaces the current
verifier only when the lower bound of the paired 95\% bootstrap interval for its
$\mathrm{SelAcc}$ improvement is positive. The loop starts from the pairwise
prompted selector. When evidence is absent or ambiguous, $\Phi$ abstains, no
pairs form, and RVD keeps its last accepted verifier. After $T$ rounds, $v_T$
is frozen and evaluated once on untouched test pools, which no earlier stage
has read.

\section{Experiments}
\label{sec:experiments}

\subsection{Experimental Setup}
\label{sec:setup}
\begin{figure*}[t]
  \centering
  \includegraphics[width=\textwidth]{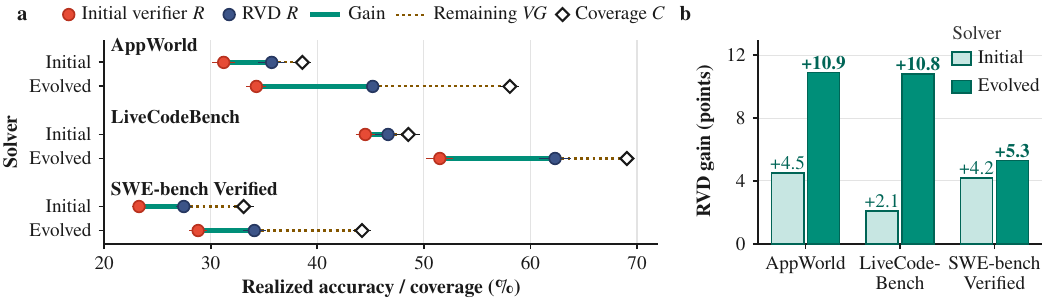}
  \caption{Solver-by-verifier interaction on the diagnostic replay subset.
    (a) Realized accuracy with each verifier against the fixed coverage of
    each solver state, with one-standard-deviation bars over five seeds.
    (b) RVD's gain over the initial verifier.}
  \label{fig:causal}
\end{figure*}

\paragraph{Benchmarks and metrics.}
The evaluation spans AppWorld~\cite{appworld2024},
LiveCodeBench~\cite{livecodebench2024}, and SWE-bench
Verified~\cite{swebench2024,swebenchverified2024}, which cover stateful application use,
time-indexed executable code, and repository repair. Before verifier scoring,
we freeze official versions and immutable 240-, 300-, and 500-task panels and
record their exact revisions and task IDs. Official execution outcomes define
checker-relative coverage. Realized accuracy on untouched test pools is the
primary metric, coverage caps it, and label precision and yield
audit the evidence policy.

\paragraph{Models and candidate pools.}
Qwen3-8B~\cite{qwen3_2025} is the main solver and verifier base. It samples
$k=8$ candidates in thinking mode at temperature 0.6, top-$p$ 0.95, and top-20
sampling, and the RVD verifier is a rank-16 LoRA adapter with 38M trainable
parameters on this frozen base. Qwen3-32B, Qwen3.6-35B-A3B~\cite{qwen36_modelcard2026},
and Gemma 3 12B IT~\cite{gemma3_2025} serve as dense-scale,
mixture-of-experts, and cross-family controls.

\paragraph{Baselines.}
Static self-verification gives a naive reference, and oracle selection gives
the coverage ceiling. Weaver~\cite{weaver2025} and V-STaR~\cite{vstar2024}
provide aggregated and learned verifier baselines, applied as selectors on the
same frozen pools of \mbox{Table~\ref{tab:frozen_pool}}. The \emph{pairwise prompted selector} adapts the frozen
pairwise judgment protocol of Pairwise Validator~\cite{pairwisevalidator2026} to
candidates from one pool. A frozen GPT-5.5 snapshot
(\texttt{gpt-5.5-2026-04-23})~\cite{gpt55_modelcard2026} serves as a stronger
closed judge. GEPA~\cite{gepa2026}
and AgentFlow~\cite{agentflow2026} are the solver and harness routes in the
budget-accounted comparison of Table~\ref{tab:matched_compute}.

\paragraph{Protocols.}
A prequential check scores each task before
its evidence can affect later updates, and final-test tasks never affect
evidence rules, prompts, gates, or training. Invalid model
actions count as incorrect, while infrastructure failures get a visible
code and one retry. Costs are GPU-hours for rollout, verifier
training, scoring, and solver adaptation.

\paragraph{Statistics.}
The frozen-pool table reports five-seed means and standard deviations.
Verifier comparisons are paired on task, seed, and pool, and they use a 10,000-replicate hierarchical bootstrap with
Holm-adjusted $p$-values. Clustering shared task IDs across seeds changes these
interval widths by at most 0.3 points. Route and cross-model results report
three-seed means. The pilot, frozen test, diagnostic replay, route, and
ablation pools are generated separately, so values are compared within each set, and the ablation contrasts
carry paired 95\% intervals over five seeds. Averages, gains, and ratios use unrounded means.

\subsection{Main Results}

RVD is the most accurate practical selector on identical pools.
Table~\ref{tab:frozen_pool} replays every selector on the same candidate pools,
so coverage is fixed and every difference in $R$ comes from selection. Among
open-weight selectors, RVD reaches the highest average accuracy, 47.4 against
44.2 for the strongest baseline, the pairwise prompted selector, and 42.9 and
43.1 for the aggregated and learned verifiers of Weaver and V-STaR. Its gains of
4.7 points on AppWorld and 4.1 points on LiveCodeBench remain significant after
Holm adjustment, and averaged over the three benchmarks RVD recovers 23.8\% of
the headroom that the prompted selector leaves below oracle coverage. The gain is
largest where correct candidates are rarest. On AppWorld test pools with 1--2,
3--5, and 6--7 of 8 candidates correct, RVD gains 11.7, 8.6, and 4.6 points. On
SWE-bench Verified, sparse supervision limits the gain to 0.8 points. The
benchmark's headroom of 11.8 points is close to the
11.2 of LiveCodeBench, but only 18\% of its eligible candidates receive labels,
against 46\% on AppWorld.
Label noise and model capacity are not the bottleneck, since precision is
91.4\% and a 32B base reaches 34.9.

RVD comes within 0.6 to 1.2 points of the closed GPT-5.5 judge, a difference
that is not statistically significant, while training only 38M parameters on an
8B base. The two
selectors are complementary, since averaging their ranks gives 46.3, 64.7, and
36.1, a gain of $+0.7$ $[0.2, 1.2]$ over GPT-5.5 alone. Unlike an API judge, RVD
runs where trajectories cannot leave the premises, at a cost of 6.2 extra
GPU-hours on AppWorld. On AppWorld and LiveCodeBench, the gains extend
across model scales and families, at 1.5 to 4.7 points for Qwen3-32B,
Qwen3.6-35B-A3B, and Gemma 3 12B IT.

Table~\ref{tab:matched_compute} shows which quantity each adaptation route
changes. Solver routes raise coverage, and AgentFlow reaches the highest
coverage on every benchmark. RVD raises realized accuracy at base-solver
coverage. On AppWorld, it gains 9.8 points over no adaptation against 6.9 for
GEPA at its own budget, whereas on LiveCodeBench and SWE-bench Verified GEPA gains more, 7.8 and
4.8 points against 6.4 and 3.4. Solver evolution also widens the
verification gap on these route pools, by an average of 3.3 points for GEPA and
4.0 for AgentFlow over no adaptation. The two kinds of adaptation combine well, as
GEPA + RVD reaches the highest realized accuracy on all three benchmarks, at
47.6, 61.4, and 35.0. The boundary analysis compares the routes at matched
compute.

Verifier adaptation pays off more after the solver evolves.
Figure~\ref{fig:causal} crosses initial and evolved solvers with the initial
verifier and RVD on a diagnostic replay subset. From the initial to the evolved solver, the gain from RVD grows
from 4.5 to 10.9 points on AppWorld, from 2.1 to 10.8 on LiveCodeBench, and
from 4.2 to 5.3 on SWE-bench Verified. The initial verifier here is the pilot's
fixed self-verifier, a weaker reference than the pairwise prompted selector of
Table~\ref{tab:frozen_pool}. The same pattern holds against a strong fixed
judge. On evolving AppWorld GEPA pools, RVD retrained each round reaches 44.7
by round 10 against 42.6 for a fixed GPT-5.5 judge, a gain of $+2.1$
$[0.5, 3.7]$.

\subsection{Ablation Studies}

\begin{table}[t]
\centering
\small
\setlength{\tabcolsep}{4.5pt}%
\begin{tabularx}{\columnwidth}{>{\raggedright\arraybackslash}Xcccc}
\specialrule{\heavyrulewidth}{0pt}{0pt}
\rowcolor{headgray}
\rule{0pt}{3.0ex}Variant & App.\ $R$ & LCB $R$ & Prec. & Yield \\[0.9ex]
\specialrule{\lightrulewidth}{0pt}{\belowrulesep}
\rowcolor{oursrow}
\textbf{Full RVD} & \textbf{45.3} & \textbf{62.3} & 95.5 & 46.0 \\
\midrule
\multicolumn{5}{l}{\textbf{\textit{Auditable evidence}}} \\
\ - \textit{w/} outcome labels~($y$) & 42.1 & 60.6 & 97.8 & 20.0 \\
\ - \textit{w/o} abstention & 43.3 & 60.0 & 84.2 & 91.0 \\
\ - \textit{w/} shuffled evidence & 36.2 & 53.1 & 50.1 & 46.0 \\
\midrule
\multicolumn{5}{l}{\textbf{\textit{Selection-aligned distillation}}} \\
\ - \textit{w/o} pairwise ranking & 44.1 & 61.0 & 95.5 & 46.0 \\
\ - \textit{w/} direct evidence score & 41.6 & 59.8 & 95.5 & 46.0 \\
\midrule
\multicolumn{5}{l}{\textbf{\textit{Gated development loop}}} \\
\ - \textit{w/o} continual retraining & 44.8 & 61.6 & 95.4 & 46.0 \\
\ - \textit{w/o} gate & 44.8 & 62.0 & 95.1 & 46.0 \\
\midrule
Pairwise prompted selector & 40.5 & 58.4 & --- & --- \\
\bottomrule
\end{tabularx}
\caption{Ablations on AppWorld (App.) and LiveCodeBench (LCB), mean over
seeds (\%). Prec.\ and yield are for App.}
\label{tab:ablations}
\end{table}

The gain comes from the retrospective evidence itself. In a separate five-seed
sweep, Table~\ref{tab:ablations} isolates RVD's components on AppWorld and
LiveCodeBench, where full RVD reaches 45.3 and 62.3 and the pairwise prompted
selector 40.5 and 58.4. The outcome-supervised
control builds within-pool pairs from official development outcomes with the
same pools, architecture, and update budget and trails by 3.2 and 1.7 points.
Its 20.0\% yield counts candidates kept after a mixed-pool filter and a cap of
one negative per positive, and lifting the cap gives 42.3 against 42.1. At the
control's pair count, RVD still leads by $+1.8$ $[0.6, 3.0]$
and $+1.1$ $[0.2, 2.0]$. A pointwise SWE-Gym-style outcome verifier reaches 41.2
and 59.7. The gain also does not depend on the
checker. On AppWorld, only final-goal labels (28\%) reuse checker
components, and dropping them leaves $R=44.0$ $[42.6, 45.4]$, retaining 73\%
of RVD's gain.

Label quality and the ranking objective drive the result. Removing abstention
admits ambiguous traces into the pairs, which raises yield from 46.0 to 91.0\%
but lowers precision from 95.5 to 84.2\% and
$R$ to 43.3, so precise labels matter more than many labels. Abstention does not
favor easy pools, as retained and abstained mixed-pool tasks hold 1--2, 3--5,
and 6--7 correct candidates of 8 in 41, 38, and 21\% versus 44, 36, and 20\% of
cases. Pairwise training
adds $+1.2$ $[0.4, 2.0]$ and $+1.3$ $[0.5, 2.1]$ over pointwise training, and
using the evidence directly as a selection score loses 3.7 and 2.5 points. On a
static pool, one-shot training already captures most of the gain, with
full RVD ahead by $+0.5$ $[-0.2, 1.2]$ and $+0.7$ $[-0.1, 1.5]$, and
retraining pays off once the solver evolves.

The gate protects RVD against bad updates. With clean labels, removing it
changes $R$ by only 0.3 to 0.5 points. The shuffled-evidence row disables the
gate to force updates and falls to 36.2, whereas the gated run stays at the
40.5 baseline. Gated RVD also degrades gracefully under noisy, sparse, and
delayed supervision. Flipping 10, 20, and 30\% of AppWorld training labels
gives $R$ of 43.8, 41.9, and 40.7, against 42.9, 39.4, and 36.8 without the
gate. With 25\% of the labels RVD still gains 1.9 and 1.7 points over the
prompted selector, and evidence arriving two or four rounds late gives 44.9 and
44.4 on AppWorld, against 45.3 on time.

\subsection{Boundary Analysis}

\begin{figure}[t]
  \centering
  \includegraphics[width=\columnwidth]{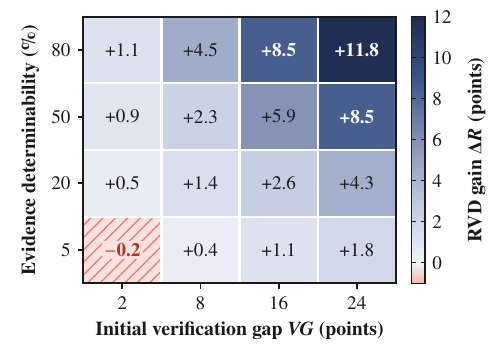}
  \caption{Mean change in realized accuracy from RVD over five seeds (points).
    Only the hatched cell is nonpositive.}
  \label{fig:boundary}
\end{figure}

Recovery requires both headroom and determinable evidence.
Figure~\ref{fig:boundary} varies the initial verification gap and evidence
determinability. With 2
points of headroom, the gain stays at or below 1.1 points at every
determinability level, and with 5\% determinability at or below 1.8 at every
headroom level, whereas 24 points of headroom and 80\% determinability together
give $+11.8$.

This boundary turns route selection into a rule measured on development pools.
The rule adapts the verifier when the unadapted gap is at least 10 points and
the label yield of $\Phi$, its development-pool measure of determinability, is
at least 30\%, and adapts the solver otherwise, with
both thresholds read from this grid. In a first prospective
test on the three benchmarks at about 28, 50, and 68 GPU-hours, the rule picked the better route in 8 of 9 cells, against 4 for always choosing
RVD and 5 for always adapting the solver. RVD won all three AppWorld budgets, including $+9.8$ against
$+3.1$ for GEPA at matched compute, and solver routes won 5 of the 6
cells on LiveCodeBench and SWE-bench Verified.

\section{Conclusion}
\label{sec:conclusion}
Frozen-pool replay separates the candidates that a solver fails to generate
from those that its selector fails to choose, and it shows that solver evolution
can produce a Verification Plateau, in which coverage rises while realized
accuracy lags behind, even under a strong fixed judge.
RVD recovers part of the missed accuracy from
auditable post-commit evidence, with significant gains on AppWorld and
LiveCodeBench, and its gains grow with both selection headroom and evidence
determinability. Reporting coverage and
realized accuracy together turns the choice between evolving the solver and
distilling the verifier into a decision measured on development pools, and in a
first prospective test this decision picked the better route in 8 of 9 settings.

\paragraph{Limitations.}
\label{sec:limitations}
RVD recovers missed candidates and cannot create absent ones, so it needs pools
with headroom and completed tasks whose evidence transfers to later selection.
Feedback without an auditable signal, such as subjective quality judgments, lies
outside its scope. In such settings, a prompted or closed judge remains the
default, and frozen-pool diagnosis still applies on a small labeled replay
subset. Each
benchmark needs its own evidence policy, validated on development data and
frozen before testing. The SWE-bench Verified gain is not statistically
significant, one-shot training obtains most of the static-pool improvement, and
the routing test covers three benchmarks at three budgets, which does not
support general resource-allocation or cost claims.

\section*{Acknowledgments}
This work was supported in part by the National Key R\&D Program of China under
Grant 2025YFE0112300, the National Natural Science Foundation of China under
Grants 62461160259 and 92360307, and the Beijing Natural Science Foundation
under Grant L233005.

{\small
\bibliography{references}}

\clearpage
\twocolumn[
  \begin{center}
    {\Large\bfseries Technical Appendix\par}
    \bigskip
  \end{center}
]

\appendix
\setcounter{secnumdepth}{1}
\setcounter{figure}{0}
\setcounter{table}{0}
\setcounter{equation}{0}
\renewcommand{\thefigure}{S\arabic{figure}}
\renewcommand{\thetable}{S\arabic{table}}
\renewcommand{\thealgorithm}{S\arabic{algorithm}}
\renewcommand{\theequation}{S\arabic{equation}}

\section{Development Loop}

Algorithm~\ref{alg:rvd} formalizes the gated development loop summarized in
Figure~2. Because deployment must select one candidate before
any task outcome is visible, each round splits at the moment of commitment.
Above the commit line, the frozen solver samples an ordered pool and the
current verifier $v_{t-1}$ commits to its top-scoring candidate. Below the commit line, all $k$ candidates run to completion,
the evidence policy $\Phi$ turns their execution, test, state, and tool logs
into claim-level labels, and exact duplicate trajectories never form repeated
preference pairs.

\begin{algorithm}[t]
  \caption{RVD Development Loop}
  \label{alg:rvd}
  \begin{algorithmic}[1]
    \REQUIRE frozen solver $\pi$, initial verifier $v_0$, development stream
      $\mathcal{D}_{\mathrm{dev}}$, gate slices $\{G_t\}_{t=1}^{T}$, rounds $T$
    \ENSURE frozen verifier $v_T$ for untouched test evaluation
    \STATE initialize evidence buffer $\Omega \leftarrow \emptyset$
    \FOR{round $t = 1, \ldots, T$}
      \FOR{task $x$ in the round-$t$ slice of $\mathcal{D}_{\mathrm{dev}}$}
        \STATE sample and save ordered pool $\mathcal{T}_k(x) = (\tau_1, \ldots, \tau_k)$
        \STATE set $i^* \leftarrow \arg\max_{i} v_{t-1}(\tau_i)$
        \STATE commit $\tau_{i^*}$ before outcomes are visible
        \STATE execute all $k$ candidates and log records $e$
        \STATE append non-abstained labels $\Phi(\tau_i, e)$ to $\Omega$
      \ENDFOR
      \STATE form deduplicated within-pool pairs $\mathcal{P}_t$ from $\Omega$
      \IF{$\mathcal{P}_t = \emptyset$}
        \STATE $v_t \leftarrow v_{t-1}$
      \ELSE
        \STATE train candidate $v'$ on $\mathcal{P}_t$ under ranking loss $\mathcal{L}_{\mathrm{rank}}$
        \STATE compute paired $\Delta\mathrm{SelAcc}$ of $v'$ over $v_{t-1}$ on $G_t$
        \IF{paired 95\% bootstrap LB $> 0$}
          \STATE $v_t \leftarrow v'$
        \ELSE
          \STATE $v_t \leftarrow v_{t-1}$
        \ENDIF
      \ENDIF
    \ENDFOR
    \STATE freeze $v_T$ and score untouched test pools once
  \end{algorithmic}
\end{algorithm}

The fallback and gating branches guard against updates trained on empty or
unhelpful supervision. Starting from the pairwise prompted selector $v_0$, if
absent or ambiguous evidence causes $\Phi$ to abstain so that no preference
pairs form, RVD skips retraining and keeps $v_{t-1}$. When pairs do form, the
candidate checkpoint $v'$ is evaluated once on a fresh one-use gate slice $G_t$
of 40 labeled development tasks and replaces $v_{t-1}$ only when the paired
95\% bootstrap lower bound for its $\mathrm{SelAcc}$ gain is positive.

\section{Evidence Policy and Audit}

\begin{table}[t]
  \centering
  \small
  \setlength{\tabcolsep}{4pt}
  \begin{tabularx}{\columnwidth}{>{\raggedright\arraybackslash}Xrrc}
    \specialrule{\heavyrulewidth}{0pt}{0pt}
    \rowcolor{headgray}
    \rule{0pt}{3.0ex}Evidence source & Share (\%) & Prec.\ (\%) $\uparrow$ & Evaluator \\[0.9ex]
    \specialrule{\lightrulewidth}{0pt}{\belowrulesep}
    Final-goal checks & 28 & 98.2 & Yes \\
    API validity & 31 & 96.5 & No \\
    Execution errors & 24 & 94.8 & No \\
    State transitions & 17 & 90.1 & No \\
    \midrule
    \rowcolor{oursrow}
    \textbf{All AppWorld labels} & \textbf{100} & \textbf{95.5} & --- \\
    \bottomrule
  \end{tabularx}
  \caption{AppWorld label shares, audited precision, and evaluator reuse across evidence sources.}
  \label{tab:evidence_audit}
\end{table}

Local execution records become candidate-level labels through a claim-level
contract instead of whole-task grading. Under the benchmark-specific contract
in Table~1, $\Phi(\tau, e)$ evaluates the claim that
candidate $\tau$ commits to, such as a state mutation or repository fix. It
emits $1$ only when at least one state or test check covers that claim and
every check on it passes, including recovered errors in which a failed write is
retried until the audited end state matches. It emits $0$ only when a failure
on the judged claim is never recovered, such as a rejected write that is never
retried. Partial success, where only checks missing the judged claim pass, and
conflicting evidence, where tests pass while the audited end state disagrees,
both receive $\bot$. Labeling claims instead of terminal outcomes lets pools in
which all candidates pass or all fail the official checker still form pairs,
supplying 28\% of paired development tasks. Every eligible event logs its task,
pool, and trajectory hashes, solver round, rule identifier, source, emitted
label, and abstention decision.

\begin{figure*}[t]
  \centering
  \includegraphics[width=\textwidth]{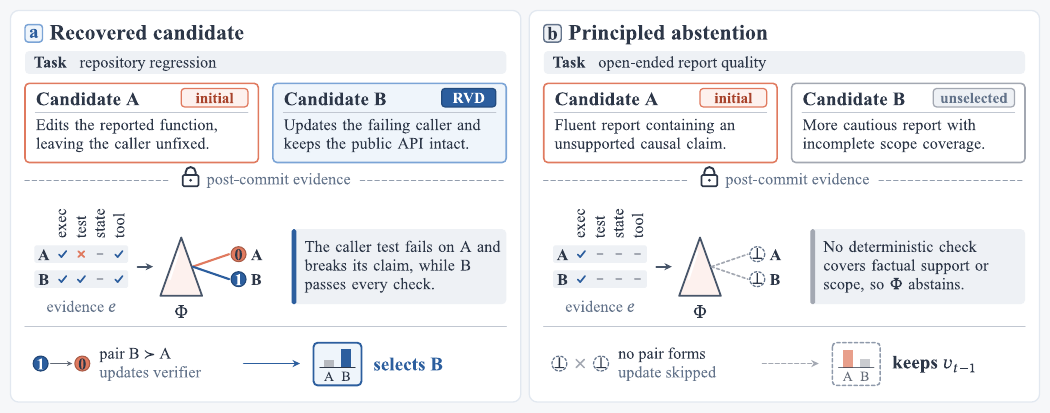}
  \caption{Two illustrative RVD outcomes matching Figure~2.
    (a) A failed caller test labels A as 0 and B as 1, forming pair
    $\mathrm{B} \succ \mathrm{A}$ so RVD selects B. (b) No deterministic
    check covers report quality, so $\Phi$ abstains and keeps $v_{t-1}$.}
  \label{fig:cases-supp}
\end{figure*}

Two-reviewer auditing verifies label quality across benchmarks and separates
execution evidence from evaluator components. Audits are stratified by
benchmark, rule, label, and solver round, with two reviewers inspecting at
least 200 emitted labels per benchmark plus matched abstentions and logging
disagreements before adjudication. Audited precision is the share of audited
emitted labels supported by the trace, reaching 95.5\% on AppWorld, 96.8\% on
LiveCodeBench, and 91.4\% on SWE-bench Verified, while yield is the share of
eligible candidates receiving a non-$\bot$ label. At matched pair counts, RVD
leads the outcome-supervised control of Table~4 by $+1.8$
$[0.6, 3.0]$ on AppWorld and $+1.1$ $[0.2, 2.0]$ on LiveCodeBench.
Table~\ref{tab:evidence_audit} decomposes AppWorld labels by source and shows
that only final-goal checks reuse evaluator components. Dropping them yields $R = 44.0$ $[42.6, 45.4]$ against 45.3 for full RVD and 40.5 for
the pairwise prompted selector, so RVD keeps 73\% of its gain without
them.

\begin{figure}[t]
  \centering
  \includegraphics[width=\columnwidth]{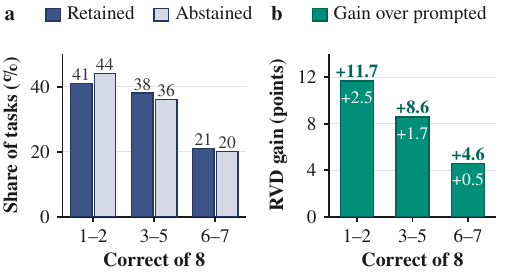}
  \caption{Abstention and pool difficulty on AppWorld. (a) Retained and
    abstained mixed development tasks by correct candidates. (b) Test gain over the
    pairwise prompted selector per tier, with each tier's share of the $+4.7$
    total in white.}
  \label{fig:difficulty}
\end{figure}

Abstention filters ambiguous traces without skewing training toward easy pools,
as Figure~\ref{fig:difficulty} shows. On AppWorld development tasks, the 46.0\% candidate yield yields at least one
preference pair on 64\% of tasks. Within mixed development pools containing
1--2, 3--5, and 6--7 correct candidates out of 8, retained tasks split 41, 38,
and 21\% compared with 44, 36, and 20\% among abstained tasks, with comparable
application mix and trajectory length. Consistent with that balanced retention,
gains on AppWorld test pools, 52\% of which are mixed, are largest on the
hardest tiers, reaching $+11.7$, $+8.6$, and $+4.6$ points, contributing
$+2.5$, $+1.7$, and $+0.5$ of the $+4.7$-point total.

\section{Illustrative Case Studies}

Figure~\ref{fig:cases-supp} contrasts two illustrative scenarios on opposite
sides of RVD's evidence contract, mirroring the commit-line flow of Figure~2. In panel~(a), a repository regression task produces two
candidate patches. Before outcomes are visible, the initial verifier commits to
candidate~A, which edits the reported function yet leaves the failing caller
unfixed. After execution, the evidence matrix records a failed caller test on~A
while candidate~B passes every check and preserves the public API. Policy
$\Phi$ emits $0$ for~A and $1$ for~B, forming pair $\mathrm{B} \succ \mathrm{A}$,
which teaches the verifier to prefer patches that repair the failing caller.

Panel~(b) shows why RVD stays silent when evaluation depends on ungrounded
judgment. Both candidates answer an open-ended report-quality task, where
candidate~A reads fluently with an unsupported causal claim and candidate~B is
more cautious with incomplete scope. Because no deterministic execution, test,
state, or tool check adjudicates factual support against scope, $\Phi$ emits
$\bot$ for both candidates. No preference pair forms, retraining is skipped,
and RVD keeps its last accepted verifier $v_{t-1}$ unchanged.

\section{Implementation and Reproducibility}

\begin{table*}[t]
  \centering
  \small
  \setlength{\tabcolsep}{5pt}
  \begin{tabularx}{\textwidth}{ll>{\centering\arraybackslash}p{0.06\textwidth}>{\raggedright\arraybackslash}X}
    \specialrule{\heavyrulewidth}{0pt}{0pt}
    \rowcolor{headgray}
    \rule{0pt}{3.0ex}Pool set & Main paper & Seeds & Quantity varied across compared rows \\[0.9ex]
    \specialrule{\lightrulewidth}{0pt}{\belowrulesep}
    Pilot development pools & Figure~3 & 5 & GEPA solver rounds 0--10 under a fixed verifier (AppWorld, LiveCodeBench) \\
    \addlinespace[2.5pt]
    Frozen test pools & Table~2 & 5 & Selector on identical pools across all three benchmarks \\
    \addlinespace[2.5pt]
    Route-specific pools & Table~3 & 3 & Adaptation route with route-specific pools and GPU-hours \\
    \addlinespace[2.5pt]
    Diagnostic replay subset & Figure~4 & 5 & Initial or evolved solver crossed with initial verifier and RVD \\
    \addlinespace[2.5pt]
    Ablation and stress pools & Table~4 & 5 & RVD component, label noise, sparsity, and feedback delay \\
    \bottomrule
  \end{tabularx}
  \caption{Inventory of the five independently generated candidate-pool sets in the main text. Because pools are generated separately, accuracy values are compared within each set and not across tables.}
  \label{tab:pool_inventory}
\end{table*}

Because the main text evaluates five separately generated candidate-pool sets,
Table~\ref{tab:pool_inventory} maps each set to its figure or table, seed
count, and varied factor. Frozen-pool replay compares selectors
within one immutable pool set so coverage stays fixed and differences in $R$
isolate selection. Route comparisons in Table~3 regenerate
pools per adaptation route and change both $C$ and $R$, while the five-seed sweep in Table~4 anchors component
ablations and stress tests.

\begin{table}[t]
  \centering
  \small
  \setlength{\tabcolsep}{4pt}
  \begin{tabularx}{\columnwidth}{>{\raggedright\arraybackslash}p{0.34\columnwidth}>{\raggedright\arraybackslash}X}
    \specialrule{\heavyrulewidth}{0pt}{0pt}
    \rowcolor{headgray}
    \rule{0pt}{3.0ex}Component & Fixed value \\[0.9ex]
    \specialrule{\lightrulewidth}{0pt}{\belowrulesep}
    \multicolumn{2}{l}{\textbf{\textit{Models and snapshots}}} \\
    Primary base & Qwen3-8B, {\footnotesize\texttt{b968826d}} \\
    Larger dense & Qwen3-32B, {\footnotesize\texttt{9216db57}} \\
    Mixture-of-experts & Qwen3.6-35B-A3B, {\footnotesize\texttt{995ad96e}} \\
    Cross-family & Gemma 3 12B IT, {\footnotesize\texttt{96b6f1ec}} \\
    Closed judge & GPT-5.5, {\footnotesize\texttt{2026-04-23}} \\
    \midrule
    \multicolumn{2}{l}{\textbf{\textit{Generation and verifier training}}} \\
    Candidates per pool & $k = 8$ \\
    Qwen sampling & temp.\ 0.6, top-$p$ 0.95, top-20 \\
    LoRA adapter & rank 16, $\alpha = 32$, dropout 0.05 \\
    Optimizer & AdamW, lr $2 \times 10^{-5}$, decay 0.01 \\
    Epochs, pair batch & at most 3, 64 \\
    \midrule
    \multicolumn{2}{l}{\textbf{\textit{Development loop and gate}}} \\
    Initial verifier $v_0$ & pairwise prompted selector \\
    Gate slice $G_t$ & 40 labeled development tasks \\
    Acceptance rule & paired 95\% lower bound $> 0$ \\
    \bottomrule
  \end{tabularx}
  \caption{Configuration fixed before final evaluation. Full model, benchmark, dataset, and container revisions are recorded in the experiment specification.}
  \label{tab:config}
\end{table}

Every setting in Table~\ref{tab:config} is locked prior to final testing so
model drift, decoding shifts, and capacity changes cannot confound selection
gains. Pinning open-weight revisions and the closed GPT-5.5 snapshot fixes base
behavior across seeds, while locking sampling at $k = 8$ candidates holds pool
generation constant across rounds. Restricting RVD to a rank-16 LoRA adapter
with 38M trainable parameters on frozen Qwen3-8B isolates verifier distillation
from backbone scaling. Official versions and immutable 240-, 300-, and 500-task
panels for AppWorld, LiveCodeBench, and SWE-bench Verified are frozen before
verifier scoring.

Two edge-case rules and structured exports complete the reproducibility
contract. Exact duplicate trajectories stay in the $k$-slot pool because they
consume rollout budget, yet they are deduplicated before pair construction so
repeats never skew ranking weights. A pool whose candidates are all invalid
contributes $C = R = 0$, and infrastructure failures receive a visible code
plus one retry before staying in the denominator, preventing survivorship
inflation of either metric. Every run exports source and container hashes,
benchmark version, immutable split and task IDs, seed, solver and verifier
revisions, ordered pool and trajectory hashes, full transcripts, official
outcomes, evidence records, cost counters, and the aggregation version.

\section{Statistical Analysis}

Uncertainty estimation mirrors the nesting of candidates within pools and pools
within seeds so intervals isolate verifier differences. For frozen-pool
evaluations, the observational unit is a task within a seed, and every selector
contrast is paired on task, seed, and ordered pool to remove generation
variance. A two-stage hierarchical bootstrap over per-seed $C$, $R$, $\VG$,
$\mathrm{SelAcc}$, precision, and yield resamples seeds and then tasks within
seeds for 10,000 replicates. Because identical task panels recur across seeds,
an alternative bootstrap clustering shared task IDs across seeds shifts
interval widths in Table~2 by at most 0.3 points. Paired
contrasts report absolute point changes with percentile 95\% intervals and
two-sided bootstrap $p$-values, with Holm adjustment covering the practical
baseline comparisons within each benchmark. Route and cross-model checks report
three-seed means, whereas the pilot criterion and key ablation contrasts
report five-seed paired 95\% intervals. Averages, gains, and
recovery ratios always use unrounded means.

Two derived quantities anchor the main text's plateau and recovery claims.
With rounds 0 and 10 prespecified on the pilot pools, ten-round gap growth is
\begin{equation}
  D = (C_{10} - C_0) - (R_{10} - R_0),
  \label{eq:plateau_d}
\end{equation}
and a Verification Plateau requires its paired 95\% bootstrap lower bound to
exceed zero, which holds on AppWorld at $15.1$ $[12.4, 17.8]$ and LiveCodeBench
at $12.8$ $[10.3, 15.3]$ and persists under fixed GPT-5.5 at $11.4$
$[8.9, 13.8]$ and $9.6$ $[7.2, 11.9]$. On frozen test pools, normalized
recovery measures the share of headroom left below oracle coverage by the
pairwise prompted selector that RVD realizes,
\begin{equation}
  \mathrm{Recovery} = \frac{R_{\mathrm{RVD}} - R_{\mathrm{prompt}}}
  {C - R_{\mathrm{prompt}}}.
  \label{eq:recovery}
\end{equation}
The 23.8\% in the main text averages Equation~\eqref{eq:recovery} from
unrounded means across the three benchmarks, excluding any benchmark with an
incomplete oracle or a denominator below five points of selection headroom.

\section{Additional Results}

RVD is the lowest-compute adaptation route on AppWorld because it leaves solver
rollouts untouched. On AppWorld, RVD adds 6.2 GPU-hours
and 38M trainable parameters to the 21.8 GPU-hour unadapted pipeline for 28.0
GPU-hours total, against 27.2 extra GPU-hours for GEPA and 50.2 with 7.6B
parameters for AgentFlow. Solver routes nearly double rollout cost from 20.0 to
39.0 and 42.0 GPU-hours, whereas RVD spends 4.8 GPU-hours on LoRA updates and
1.4 on scoring. At this 28.0 GPU-hour budget, RVD gains $+9.8$ points
over no adaptation against $+3.1$ for budget-matched GEPA.

\begin{figure}[t]
  \centering
  \includegraphics[width=\columnwidth]{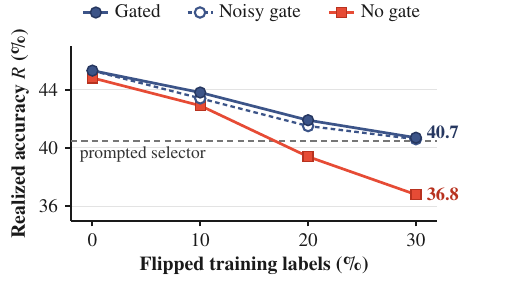}
  \caption{AppWorld $R$ under flipped training labels, five-seed means. The
    noisy gate flips the labels of $G_t$ at the same rate as the training
    labels.}
  \label{fig:noise}
\end{figure}

The one-use gate prevents RVD from falling below the pairwise prompted selector
under noisy, delayed, or sparse supervision. Figure~\ref{fig:noise} plots the
five-seed AppWorld noise tests on the ablation pools of Table~4. Flipping 10, 20, and 30\% of training labels drops ungated
RVD to 42.9, 39.4, and 36.8, falling 3.7 points below the 40.5 baseline at 30\%
noise, whereas gated RVD holds at 43.8, 41.9, and 40.7. This safeguard does not
require a noiseless gate slice, because applying the same flip rate to $G_t$
still maintains 43.4, 41.5, and 40.6. Under shuffled evidence, disabling the
gate drops accuracy to 36.2 while the gated run rejects every update and stays
at 40.5. RVD also absorbs latency and sparsity cleanly, reaching 44.9 and 44.4
when evidence arrives two or four rounds late against 45.3 on time, and keeping
gains of $+1.9$ points on AppWorld and $+1.7$ points on LiveCodeBench with 25\%
of labels.

\begin{table}[t]
  \centering
  \small
  \setlength{\tabcolsep}{3.5pt}
  \begin{tabularx}{\columnwidth}{>{\raggedright\arraybackslash}Xcc}
    \specialrule{\heavyrulewidth}{0pt}{0pt}
    \rowcolor{headgray}
    \rule{0pt}{3.0ex}Model & AppWorld $R\uparrow$ & LiveCodeBench $R\uparrow$ \\[0.9ex]
    \specialrule{\lightrulewidth}{0pt}{\belowrulesep}
    \rowcolor{oursrow}
    Qwen3-8B (primary) & 40.1/\textbf{44.8} \gain{+4.7} & 58.9/\textbf{63.0} \gain{+4.1} \\
    \midrule
    Qwen3-32B & 48.7/\textbf{51.4} \gain{+2.7} & 66.4/\textbf{69.9} \gain{+3.4} \\
    Qwen3.6-35B-A3B & 54.3/\textbf{58.1} \gain{+3.9} & 70.5/\textbf{72.0} \gain{+1.5} \\
    Gemma 3 12B IT & 37.0/\textbf{41.7} \gain{+4.7} & 53.6/\textbf{57.3} \gain{+3.8} \\
    \bottomrule
  \end{tabularx}
  \caption{Scale and family checks on identical pools. Cells show prompted/RVD $R$ (\%) and unrounded-mean gain.}
  \label{tab:model_validation}
\end{table}

Selection gains transfer across larger dense backbones, mixture-of-experts
architectures, and an independent model family. Table~\ref{tab:model_validation}
replays each model on identical pools over five seeds for primary Qwen3-8B and
three seeds for the remaining controls. RVD improves over the pairwise prompted
selector in all eight cells, by 1.5 to 4.7 points.

\section{Integrity Invariants}

\paragraph{Temporal and split isolation.}
Task outcomes and post-commit environment logs become readable only after the
current verifier commits to one trajectory, keeping selection strictly
pre-commit at every round. Untouched test tasks never enter training, prompt or
rubric editing, evidence-policy revision, or gate slices, preventing test
outcomes from shaping any evaluated checkpoint.

\paragraph{Replay and oracle consistency.}
Replaying a frozen pool never regenerates candidates or alters candidate order,
so coverage stays identical across compared selectors. Every complete-oracle
record satisfies $R \le C$, and substituting oracle selection on every saved
pool reproduces $R = C$ exactly, ruling out checker mismatch or aggregation
errors.

\paragraph{Protocol separation and provenance.}
Rows compared in frozen-pool tables share one ordered pool hash. Every reported number traces to
archived task records, a fixed configuration record, and a versioned
aggregation script.

\end{document}